\pdfoutput=1
\ifdefined\pdfminorversion\pdfminorversion=7\fi 
\documentclass[letterpaper, 10pt, conference]{IEEEtran}
\IEEEoverridecommandlockouts

\usepackage{cite}
\usepackage{amsmath,amssymb,amsfonts}
\usepackage{graphicx}
\usepackage{booktabs}
\usepackage{multirow}
\usepackage[table]{xcolor}
\usepackage{url}
\usepackage{microtype}
\usepackage{capt-of}

\definecolor{oursbg}{HTML}{F2F2F2}

\AtBeginDocument{%
  \setlength{\abovedisplayskip}{5pt plus 1.5pt minus 1.5pt}%
  \setlength{\belowdisplayskip}{5pt plus 1.5pt minus 1.5pt}%
}

\title{\LARGE \bf
EchoLoco: Adapting Kinematic Motion Planners to\\
Pre-Trained Humanoid Whole-Body Controllers
}

\author{\textbf{Siyuan Fan}$^{*}$, \textbf{Weijie Dong}$^{*\dagger}$, \textbf{Lijuan Ma}, \textbf{Xuefeng Lu}, \textbf{Fei Shi}, \textbf{Ling Liu}, \textbf{He Wang}\\
{\normalsize ZTE Corporation}%
\thanks{$^{*}$Equal contribution. $^{\dagger}$Corresponding author.}%
}

\makeatletter
\let\EL@oldmaketitle\@maketitle
\renewcommand{\@maketitle}{\EL@oldmaketitle
  \begin{center}
    \setcounter{figure}{0}
    \includegraphics[width=\textwidth, trim=0 97 3 119, clip]{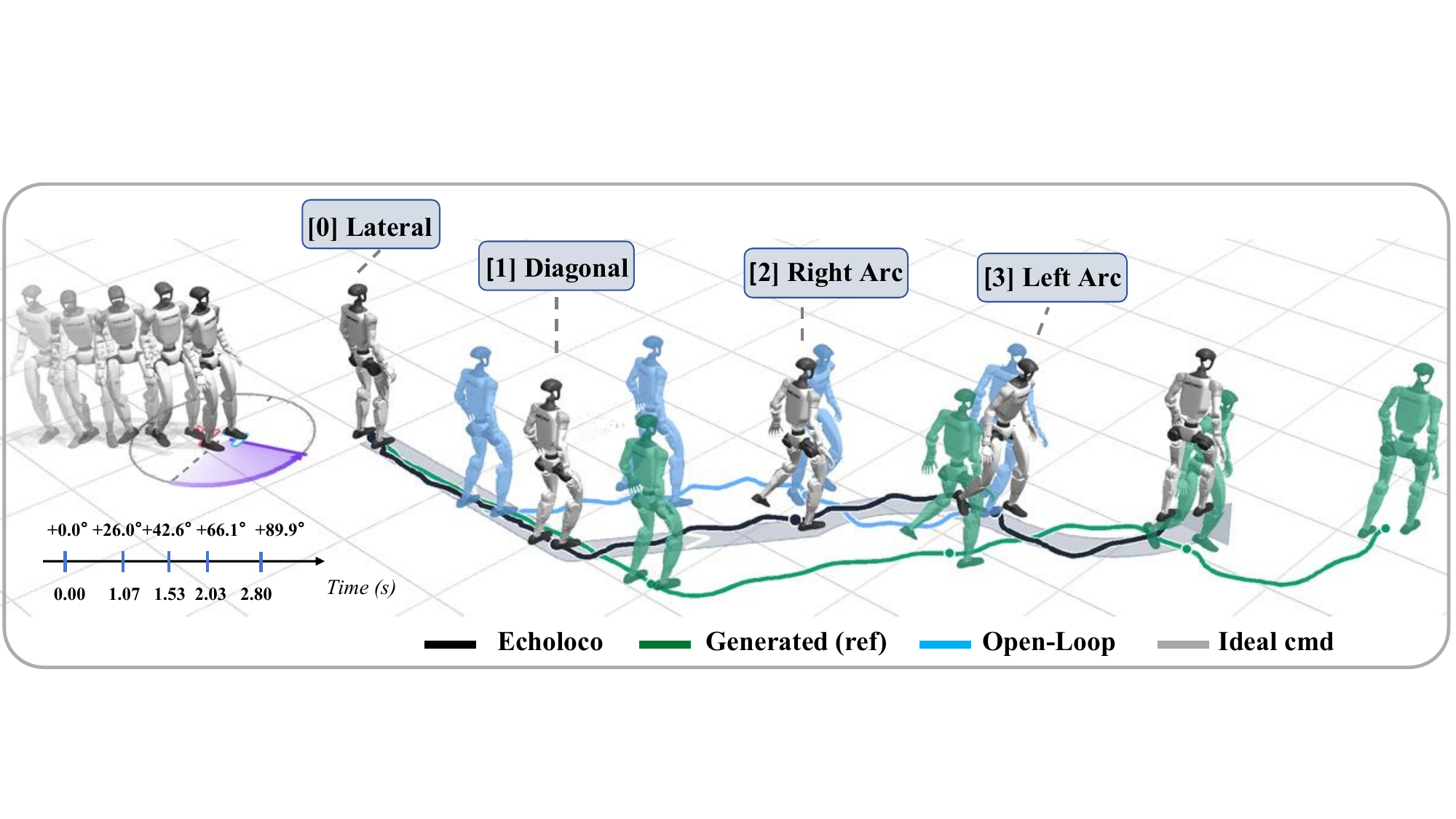}
    \captionof{figure}{\textsc{EchoLoco} in simulation on a sequence of lateral, diagonal, right-arc, and left-arc walking. Black: root path executed with \textsc{EchoLoco}; blue: open-loop execution; green: reference generated by the planner; gray: ideal commanded path. The inset shows a $90^\circ$ in-place pivot completed in $2.8\,\text{s}$.}
    \label{fig:teaser}
  \end{center}
  \vspace{-6pt}}
\makeatother

\begin{document}
\bstctlcite{IEEEexample:BSTcontrol}

\maketitle
\setcounter{figure}{1}
\thispagestyle{empty}
\pagestyle{empty}

\begin{abstract}
Pairing a kinematic motion planner trained on human motion data with a pre-trained whole-body tracking controller, or tracker, gives humanoids natural gaits, but the tracker does not execute the plan exactly. Their tracking errors accumulate into drift and differ between trackers. Existing remedies fine-tune the planner or the tracker with reinforcement learning (RL) in simulation for every new tracker, or rely on external localization. We present \textsc{EchoLoco}, which adapts a single planner to a given tracker without modifying either network. The planner is conditioned on the remaining heading and a bounded pose error and is trained on kinematic data alone, enabling natural pivot turns to a target angle and drift recovery at the commanded speed. For each tracker, an execution model learned from short simulation rollouts predicts the realized planar displacement from the queued reference and joint-state feedback. It serves as proprioceptive odometry at deployment and supplies gradients to train a command correction policy that rescales the planner's input command. Across three trackers in simulation, \textsc{EchoLoco} reduces translational drift by $54\%$ to $76\%$ relative to odometry from the planned kinematic reference and attains the lowest translational drift among all compared methods, including RL fine-tuning of the planner or the tracker, without new simulation rollouts. On the tracker with the strongest yaw under-tracking, it reduces turn heading error by $42\%$ relative to ground-truth pose feedback. Onboard a Unitree G1, it runs in real time and reduces drift relative to open-loop and inertial odometry baselines.
\end{abstract}


\section{Introduction}
\label{sec:intro}

Learning whole-body control from large human motion corpora has produced general-purpose whole-body tracking controllers, or trackers, that reproduce thousands of behaviors~\cite{peng2018deepmimic,luo2023phc,he2024omnih2o,he2025hover,fu2024humanplus,chen2025gmt,yin2026unitracker,zeng2026scalebfm,luo2025sonic,li2026bfmzero}. In tracking mode, these policies follow a given reference motion, so task-level locomotion requires a planner that generates references in real time from task commands. A kinematic motion planner trained on human motion data, typically a diffusion or flow-matching model, is a common choice because it produces smooth, human-like references without physics simulation~\cite{zhang2026learning,gu2026refinedp,chen2026reactivebfm,olkin2026gti,ma2026passage,luo2026supersonic}.

Because such a planner ignores the tracker's closed-loop dynamics, planned and executed motion diverge during deployment~\cite{gu2026refinedp,olkin2026gti}. The divergence is tracker-specific. ScaleBFM~\cite{zeng2026scalebfm} shows phase-dependent velocity tracking lag, SONIC~\cite{luo2025sonic} responds to a multi-frame quantized lookahead window, and BFM-Zero~\cite{li2026bfmzero} shows a low-speed dead zone, lateral-yaw coupling, and severe yaw under-tracking, completing roughly half of a requested $180^\circ$ turn. Existing systems fine-tune the tracker for a given planner~\cite{zhang2026learning}, fine-tune the planner or tracker-specific latent tokens with RL in simulation~\cite{gu2026refinedp,omar2026diplo,olkin2026gti,ma2026passage,luo2026supersonic}, or feed externally localized robot states back into the planner's motion history~\cite{chen2026reactivebfm,han2026hipc}. These approaches require millions of simulation steps per tracker, retraining of policies that are increasingly released with fixed, non-differentiable weights, or external localization.

\begin{figure}[t]
\centering
\includegraphics[width=\columnwidth, trim=1 241 7 18, clip]{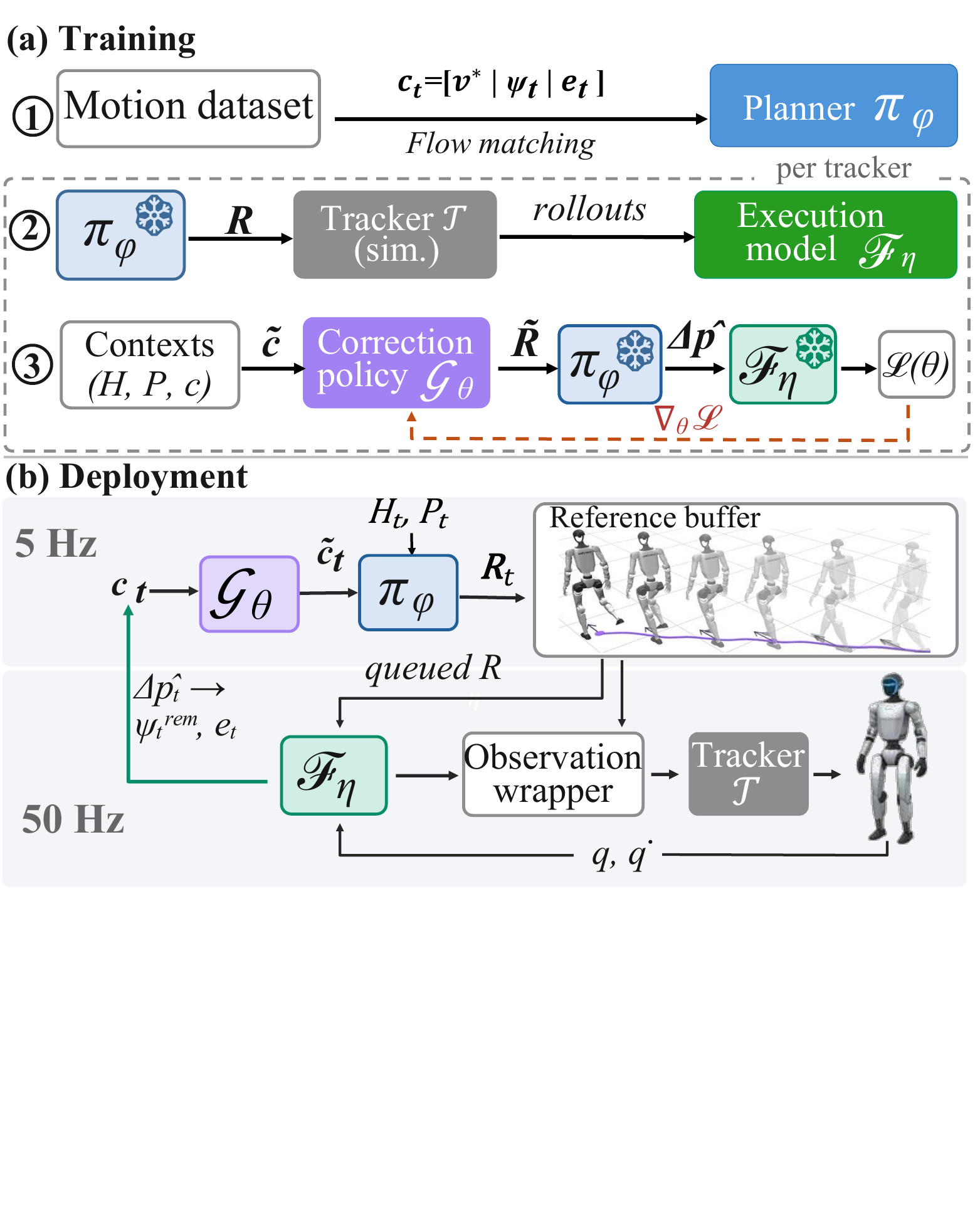}
\caption{Overview of \textsc{EchoLoco}. (a) Training proceeds in three stages. Stage 1 trains the planner $\pi_\phi$ once on kinematic motion data. For each tracker, stage 2 fits the execution model $\mathcal{F}_\eta$ to simulation rollouts of the frozen planner and tracker, and stage 3 trains the command correction policy $\mathcal{G}_\theta$ by backpropagating through the frozen $\pi_\phi$ and $\mathcal{F}_\eta$ without new rollouts. (b) Deployment: $\mathcal{F}_\eta$ estimates the realized displacement from the queued reference and joint states, which updates the command of the next planning cycle. Snowflakes mark frozen networks.}
\label{fig:framework}
\end{figure}

Adapting a planner to a pre-trained tracker without external localization raises three problems. First, the planner's interface is too narrow. A velocity command~\cite{huang2024diffuseloco,zhang2026learning} specifies neither how much of a turn remains nor how to recover accumulated drift without changing the commanded speed. Second, the planner needs an estimate of how far the robot actually moved. Odometry from the planned kinematic reference ignores slip, while contact-aided and learned inertial estimators~\cite{hartley2020contact,liu2020tlio} suffer from impact noise and gyroscope drift. Third, even exact pose feedback arrives only after a step is executed, so systematic velocity lag and yaw under-tracking call for feedforward compensation.

A learned execution model of the tracker~\cite{jordan1992distal} can address the last two problems: at deployment, it estimates the realized displacement, and during training, it provides gradients for compensation~\cite{liao2026supermimic}. Using one model for both roles, however, requires that compensation keep the model valid. Fine-tuning the tracker~\cite{he2025asap} changes the closed-loop dynamics the model was fitted to, and fine-tuning the planner~\cite{ren2025dppo} must stay close to its prior to keep references within the model's training distribution~\cite{yu2020mopo,li2025rwmu}, which limits compensation.

We present \textsc{EchoLoco}, illustrated in Fig.~\ref{fig:teaser}, which adapts a kinematic motion planner to a given pre-trained tracker while keeping both networks fixed. The planner is conditioned on the remaining heading and a bounded pose error and is trained on kinematic clips by decomposing their displacement into steady velocity and error terms, so it can execute natural pivot turns to a target angle and recover drift at the commanded speed. For each tracker, an execution model learned from short simulation rollouts predicts the realized planar displacement from the queued reference and joint-state feedback, and serves as proprioceptive odometry. Differentiated together with the planner, the same model trains a command correction policy that applies multiplicative gains to the planner's input command. Because corrections enter only through the command, generated references remain within the planner's motion distribution and the odometry remains accurate. Fig.~\ref{fig:framework} summarizes its training and deployment.

We evaluate \textsc{EchoLoco} with three architecturally different trackers, ScaleBFM, SONIC, and BFM-Zero, in simulation and onboard a Unitree G1. \textsc{EchoLoco} outperforms contact-aided inertial filtering and learned inertial odometry on every tracker, attains the lowest translational drift without new simulation rollouts, and on BFM-Zero reduces turn heading error by $42\%$ relative to ground-truth pose feedback. Our contributions are:
\begin{itemize}
    \item A goal-conditioned motion planner, trained on kinematic data alone, that accepts the remaining heading and a bounded pose error to execute natural pivot turns to a target angle instead of shuffling in place and to recover drift at the commanded speed.
    \item A tracker-specific execution model that predicts the realized planar displacement from the queued reference and joint-state feedback. Deployed as proprioceptive odometry, it runs asynchronously with the planner and remains accurate under planning overruns.
    \item A command correction policy, trained by differentiating through the planner and the execution model without new simulation rollouts, that keeps both networks fixed and requires no RL fine-tuning.
\end{itemize}

\section{Related Work}
\label{sec:related}

\subsection{Whole-Body Motion Trackers}
Physics-based motion imitation has progressed from single-clip skills~\cite{peng2018deepmimic} and simulated avatars~\cite{luo2023phc,luo2024pulse} to humanoid policies for teleoperation and multi-mode tracking~\cite{cheng2024exbody,he2024omnih2o,fu2024humanplus,he2025hover}. Scaling to large motion corpora has produced general-purpose trackers trained by supervised imitation~\cite{chen2025gmt,yin2026unitracker,zeng2026scalebfm,luo2025sonic} or unsupervised RL~\cite{li2026bfmzero}. These trackers differ in their interfaces. ScaleBFM~\cite{zeng2026scalebfm} conditions a causal Transformer on local rigid-body targets, and UniTracker~\cite{yin2026unitracker} distills a global tracking teacher into a variational student. SONIC~\cite{luo2025sonic} and SuperSONIC~\cite{luo2026supersonic} encode lookahead windows into quantized motion tokens, whereas BFM-Zero~\cite{li2026bfmzero} projects future states onto a forward-backward latent space~\cite{pirotta2024fast}. They also deviate from the reference in different ways. \textsc{EchoLoco} treats each tracker as fixed and non-differentiable and interacts with it only through a kinematic reference buffer, without modifying its weights or binding the planner to its token space~\cite{luo2024pulse,luo2026supersonic}.

\subsection{Motion Planning for Humanoid Trackers}
Hierarchical systems generate references at deployment with diffusion or flow-matching models~\cite{peebles2023dit,lipman2023flow,chi2023diffusionpolicy,tevet2023mdm}. Keyframe- and waypoint-guided planners~\cite{karunratanakul2023gmd,tessler2024maskedmimic,tevet2024closd,liao2025beyondmimic} and closed-loop planners such as ReactiveBFM~\cite{chen2026reactivebfm}, HIPC~\cite{han2026hipc}, and perceptive traversal planners~\cite{ma2026passage,olkin2026gti} condition on world-frame targets or exteroception. They therefore require global localization, and when measured robot states are written back into the motion history, they rely on self-rollout curricula or blending heuristics to limit distribution shift. Velocity-conditioned planners~\cite{huang2024diffuseloco,zhang2026learning} avoid global localization and keep a clean reference history, but a velocity command cannot specify the angular extent of a pivot turn or recover accumulated drift without altering the commanded speed. Our planner retains local, map-free control and adds goal conditioning on the remaining heading and the pose error, trained on kinematic data alone.

\subsection{Compensating Planning-Execution Mismatch}
One line of work fine-tunes the tracker for a given planner~\cite{zhang2026learning}, fine-tunes the planner against a pre-trained tracker with algorithms such as DPPO~\cite{serifi2024robot,ren2025dppo,zhang2025reinflow,omar2026diplo,olkin2026gti,ma2026passage,luo2026supersonic}, or adapts both~\cite{gu2026refinedp}. These methods require millions of simulation steps per tracker and produce tracker-specific planner copies. A second line estimates the robot state with contact-aided inertial filtering~\cite{hartley2020contact} or learned inertial odometry~\cite{liu2020tlio}; such feedback is affected by impact noise and gyroscope drift and acts only after a step is executed. Residual policies on the tracker's actions~\cite{he2025asap,zhao2025resmimic,li2026graft} compensate execution error directly but change the closed-loop dynamics that any learned model of the tracker must capture.

A third line optimizes policies through learned differentiable models~\cite{jordan1992distal,fussell2021supertrack,yao2022controlvae}. Learned world models replace simulator rollouts with differentiable or uncertainty-aware surrogates for policy optimization. SuperMimic~\cite{liao2026supermimic} trains humanoid trackers by backpropagation through a multi-step differentiable dynamics model instead of PPO~\cite{schulman2017ppo}, and uncertainty-aware world models enable policy learning from logged real-robot data~\cite{li2025rwmu}. Our execution model can be viewed as a reduced-order world model of the tracker: rather than predicting full-body states, it predicts the planar displacement that the tracker realizes for a given reference. Unlike models used only for training~\cite{fussell2021supertrack,liao2026supermimic}, it also serves as odometry at deployment. Since policies optimized against a learned model may exploit inputs outside its training distribution~\cite{yu2020mopo,li2025rwmu}, this second role requires corrections that keep the planner's references within that distribution.

\section{Method}
\label{sec:method}

\textsc{EchoLoco} keeps the planner and the tracker fixed at deployment, as shown in Fig.~\ref{fig:framework}. Sections~\ref{subsec:data} to~\ref{subsec:correction} describe the training data, the planner, the execution model, and the correction policy.

\subsection{Motion Dataset}
\label{subsec:data}
A planner shared across trackers requires a kinematic dataset that covers omnidirectional gaits, discrete turns, and mode transitions without encoding any tracker's execution bias. We extract walking, curved walking, and standing clips from retargeted human motion capture in BONES-SEED~\cite{bones2025seed}. Because motion-capture archives rarely cover uniform turn angles or fast lateral and diagonal walking, we add kinematic trajectories synthesized with Kimodo~\cite{rempe2026kimodo}: alternating-foot in-place turns from $1^\circ$ to $180^\circ$, and lateral and diagonal gaits. Between steady gaits, we generate short transitions with MotionBricks~\cite{wang2026motionbricks}, anchored at low-speed double-support frames to avoid foot slip, and keep the native deceleration of walk-to-stop clips.

A kinematic quality filter rejects clips with foot skating, ground penetration, excessive torso tilt, single-foot twisting turns, or leg crossover. Each clip is retimed uniformly in phase so that its steady velocity matches its command label, which leaves all tracking discrepancies to the per-tracker adaptation. Synthesized clips are paired with their sagittal mirrors to remove left-right bias, and data splits are made by source clip to prevent leakage. The resulting $30\,\text{Hz}$ dataset contains $651{,}325$ training and $14{,}350$ validation windows, covering forward speeds up to $1.54\,\text{m/s}$, backward speeds up to $1.02\,\text{m/s}$, lateral speeds up to $0.80\,\text{m/s}$, diagonal speeds up to $1.53\,\text{m/s}$, and turns from $1^\circ$ to $180^\circ$. Since standing frames dominate the raw windows, we group the data into $14$ pools and sample batches with $55.5\%$ transitions, $34.6\%$ steady locomotion, and $9.8\%$ standing.

\subsection{Goal-Conditioned Motion Planner}
\label{subsec:planner}
The planner $\pi_\phi$ operates on $30\,\text{Hz}$ kinematic sequences and replans every planning cycle $\Delta t = 0.2\,\text{s}$, generating a full-body reference $\mathbf{R}_t \in \mathbb{R}^{45 \times d_x}$ of $45$ frames, or $1.5\,\text{s}$. Each window is expressed in a local horizontal frame aligned with the root at its first frame, so no global pose is required. For a humanoid with $n_q$ joints, each frame $\mathbf{x} \in \mathbb{R}^{d_x}$, $d_x = n_q + 9$, contains the joint angles $\mathbf{q}$, the planar root position $(p_x, p_y)$, the root height $p_z$, and a 6-D root orientation~\cite{zhou2019continuity}. At cycle $t$, $\pi_\phi$ conditions on a $15$-frame reference history $\mathbf{H}_t$, taken from previous plans rather than measured states; a committed prefix $\mathbf{P}_t$ of $12$ frames, or $0.4\,\text{s}$, carried over from the previous plan, which forms the first $12$ frames of $\mathbf{R}_t$; and a command $\mathbf{c}_t \in \mathbb{R}^{10}$. Since the plan advances by six frames per cycle, the last six frames of the prefix form a $0.2\,\text{s}$ reserve that keeps the reference continuous and covers a late planning cycle.

\textit{Goal conditioning.} A body-frame velocity command $\mathbf{v}^* = [v_x^*, v_y^*, \omega_z^*]^\top$ suits steady walking, where the gait cycle is governed by velocity and consecutive steps differ mainly in phase. Human-like in-place turns, by contrast, are bounded maneuvers whose step opening and braking timing depend on the target angle rather than on yaw rate alone: a $45^\circ$ and a $90^\circ$ pivot can share the same angular speed yet each land on the target heading in a single step. Given $\omega_z^*$ alone, the planner cannot determine when to decelerate and instead produces multi-step shuffling. During walking, recovering accumulated drift through $\mathbf{v}^*$ alone also perturbs the commanded gait speed, whereas a separate pose-error input lets the planner add kinematic velocity compensation to the reference while preserving the gait of $\mathbf{v}^*$. We therefore extend the command to
\begin{equation}
\begin{aligned}
\mathbf{c}_t = \big[&\mathbf{v}^{*\top},\, \sin\psi^{\text{rem}}_t,\, \cos\psi^{\text{rem}}_t,\, \psi^{\text{rem}}_t/\pi,\, |\psi^{\text{goal}}|/\pi, \\
&e_{x,t}/B_{xy},\, e_{y,t}/B_{xy},\, e_{\psi,t}/B_\psi\big]^\top,
\end{aligned}
\label{eq:command}
\end{equation}
where $\psi^{\text{goal}}$ is the requested turn angle, $\psi^{\text{rem}}_t$ the remaining heading, and $\mathbf{e}_t = (e_{x,t}, e_{y,t}, e_{\psi,t})$ a body-frame pose error with bounds $B_{xy}$ and $B_\psi$. During in-place turns, $\mathbf{v}^*$ and $\mathbf{e}_t$ are zero, and the remaining heading is updated as $\psi^{\text{rem}}_t = \psi^{\text{rem}}_{t-1} - \Delta\hat{\psi}_{t-1}$. During walking, the turn entries stay at $(0, 1, 0, 0)$, a local target pose advances by integrating $\mathbf{v}^*$ over $\Delta t$, and $\mathbf{e}_t$ is the error between this target and the estimated pose, clipped to the bounds and reset at stops. Both updates use the displacement $\Delta\hat{\mathbf{p}}_{t-1}$ estimated in Section~\ref{subsec:exec_model}.

\textit{Training.} We implement $\pi_\phi$ as a Diffusion Transformer~\cite{peebles2023dit} trained with flow matching along linear interpolation paths~\cite{lipman2023flow} to generate the $33$ frames after the committed prefix, conditioned on $(\mathbf{H}_t, \mathbf{P}_t, \mathbf{c}_t)$. A forward-kinematics loss regularizes the full-body output, and self-generated turn histories are replayed during training to reduce autoregressive drift. In the dataset, clip kinematics provide $\mathbf{v}^*$ and the turn angles directly, but the pose error is always zero, since retimed clips contain no tracking slip. To teach the planner to recover drift without physics simulation, we relabel a random subset of steady walking windows: given a sampled bounded error $\mathbf{e}$, we split the clip's planar displacement $\Delta\mathbf{p}_{T_c}$ over the generated horizon $T_c = 1.1\,\text{s}$ as
\begin{equation}
\Delta\mathbf{p}_{T_c} = \mathbf{v}^* T_c + \mathbf{e},
\label{eq:decomp}
\end{equation}
and label the window with the velocity command $\mathbf{v}^* = (\Delta\mathbf{p}_{T_c} - \mathbf{e})/T_c$ and the pose error $\mathbf{e}$. Transitions between gait modes keep $\mathbf{e} = \mathbf{0}$ to preserve sharp transients. The planner thus acquires kinematic velocity compensation: it absorbs $\mathbf{e}_t$ over the next $T_c$ while keeping the gait of $\mathbf{v}^*$, correcting both its own reference-generation drift and closed-loop tracking residuals. After training, $\pi_\phi$ is shared unchanged across all trackers and sampled with deterministic Euler integration.

\textit{Tracker interface.} The reference is upsampled to a $50\,\text{Hz}$ full-body reference buffer by linear and spherical interpolation followed by forward kinematics, with a short linear cross-fade over uncommitted frames at command switches. Parameter-free observation wrappers extract each tracker's native targets from this buffer, whether local rigid-body targets, quantized lookahead windows, or latent projections. The tracker $\mathcal{T}$ closes its own $50\,\text{Hz}$ loop on measured joint states and its balance IMU, and realizes a body-frame planar displacement $\Delta\mathbf{p}_t = (\Delta x_t, \Delta y_t, \Delta\psi_t)$ over each cycle, whereas the root trajectory of a reference $\mathbf{R}$ prescribes the planned displacement $\Delta\mathbf{p}_{\text{ref}}(\mathbf{R})$ over the same interval.

\subsection{Execution Model and Proprioceptive Odometry}
\label{subsec:exec_model}
The realized displacement $\Delta\mathbf{p}_t$ differs from $\Delta\mathbf{p}_{\text{ref}}$, but it can neither be measured without external localization nor be differentiated through $\mathcal{T}$. We therefore learn an execution model $\mathcal{F}_\eta$ from short simulation rollouts of $\mathcal{T}$. From the planner's perspective, $\mathcal{F}_\eta$ acts as a reduced-order world model of the closed-loop tracker and robot: it estimates $\Delta\mathbf{p}_t$ at deployment and provides gradients with respect to the reference during training.

\textit{Architecture.} $\mathcal{F}_\eta$ is an ensemble of $M$ networks that combine dilated convolutions and self-attention. Each member $m$ encodes the history $\mathbf{H}_t$ and a queued reference $\mathbf{R}_{t,1:L} \in \mathbb{R}^{L \times d_x}$, $L \in [12, 45]$. A reference branch $\mathbf{f}^{(m)}_{\text{ref}}(\mathbf{H}_t, \mathbf{R}_{t,1:L})$ predicts the $0.2\,\text{s}$ planar displacement as $\Delta\mathbf{p}_{\text{ref}}$ plus a learned residual, and an auxiliary head reconstructs the full-body reference during training. A joint-feedback branch $\mathbf{h}^{(m)}_{\text{joint}}$ with a zero-initialized output layer takes the measured joint positions, velocities, and their tracking errors $(\mathbf{q}, \dot{\mathbf{q}}, \mathbf{q} - \mathbf{q}_{\text{ref}}, \dot{\mathbf{q}} - \dot{\mathbf{q}}_{\text{ref}})$ over the history and the just-executed cycle, capturing motor lag and low-speed dead zones from joint states alone. The member output is $\mathbf{f}^{(m)} = \operatorname{sg}(\mathbf{f}^{(m)}_{\text{ref}}) + \mathbf{h}^{(m)}_{\text{joint}}$, where the stop-gradient $\operatorname{sg}(\cdot)$ trains the joint-feedback branch on the residual of the reference branch. Only $\mathbf{f}_{\text{ref}}$ is used to train the correction policy in Section~\ref{subsec:correction}, because joint-state feedback is not available before execution. Training supervises the single-cycle displacement, the auxiliary reconstruction, and a multi-step pose composition loss that limits accumulated yaw drift.

\textit{Mirror symmetry at standstill.} Integrating predicted displacements turns small network biases into drift while the robot stands, whereas enforcing left-right symmetry everywhere removes genuine asymmetries of learned trackers. Let $\mathbf{u}$ denote the inputs of a member, $\mathcal{S}_{\text{in}}$ their sagittal reflection, and $\mathcal{S}_{\text{out}} = \operatorname{diag}(1, -1, -1)$ the reflection of $(\Delta x, \Delta y, \Delta\psi)$. We split each member's output into a mirror-symmetric and an antisymmetric part, $\Delta\hat{\mathbf{p}}^{(m)}_{\pm} = \frac{1}{2}[\mathbf{f}^{(m)}(\mathbf{u}) \pm \mathcal{S}_{\text{out}}\mathbf{f}^{(m)}(\mathcal{S}_{\text{in}}\mathbf{u})]$, and combine them as
\begin{equation}
\Delta\hat{\mathbf{p}}^{(m)} = \Delta\hat{\mathbf{p}}^{(m)}_{+} + w_{\text{move}}\,\Delta\hat{\mathbf{p}}^{(m)}_{-},
\label{eq:mirror}
\end{equation}
where $w_{\text{move}} \in [0, 1]$ is a smooth ramp of the per-axis normalized magnitude of $\Delta\mathbf{p}_{\text{ref}}$ that vanishes at standstill, removing stationary bias without suppressing small turns, and reaches one during walking.

\textit{Asynchronous two-stage inference.} At deployment, the auxiliary head is removed. The $L = 39$ queued frames that the tracker follows over $[t, t + \Delta t]$ are already available from cycle $t - 1$, so in the first stage a background thread encodes them while the planner computes cycle $t$. In the second stage, at $t + \Delta t$, $\mathbf{h}_{\text{joint}}$ adds the completed joint-state window, and the ensemble mean $\Delta\hat{\mathbf{p}}_t = \frac{1}{M}\sum_{m}\Delta\hat{\mathbf{p}}^{(m)}$ updates $\mathbf{c}_{t+1}$. If a planning cycle overruns, $\mathcal{F}_\eta$ evaluates the remaining $L = 33$ buffered frames while the reserve is executed, so the odometry does not fall back to the planned reference.

\subsection{Command Correction Policy}
\label{subsec:correction}
Although $\mathcal{F}_\eta$ senses the realized displacement and $\pi_\phi$ provides kinematic compensation through $\mathbf{e}_t$, feedback alone acts only after each cycle is executed. Against a tracker with systematic speed loss or yaw under-tracking, error feedback must sustain a non-zero steady-state lag to drive compensation and cannot act ahead of the committed prefix. Removing this bias requires feedforward compensation of the tracker's execution error. Since $\mathcal{F}_\eta$ also serves as odometry, the compensation should neither change the tracker dynamics that $\mathcal{F}_\eta$ models nor move references outside the distribution on which it was trained. We therefore place a lightweight command correction policy $\mathcal{G}_\theta$ before the planner. It maps $(\mathbf{H}_t, \mathbf{P}_t, \mathbf{c}_t)$ to a corrected command $\tilde{\mathbf{c}}_t$, so that the generated references remain within the planner's motion distribution and $\mathcal{T}$ is unchanged.

\textit{Multiplicative gains.} An additive correction $\mathbf{c}_t + \Delta\mathbf{c}_t$ introduces lateral and yaw drift into straight walking whenever the swing history in $\mathbf{H}_t$ is asymmetric, and can disturb standing. $\mathcal{G}_\theta$ instead outputs eight gains $\mathbf{g}_t \in \mathbb{R}^8$, initialized to zero, that act multiplicatively on the active command components:
\begin{equation}
\begin{aligned}
\tilde{v}_x &= (1 + g_{v_x})v_x^*, \quad \tilde{v}_y = (1 + g_{v_y})v_y^* + g_{\text{arc}}\omega_z^*, \\[-2pt]
\tilde{\omega}_z &= (1 + g_{\omega_z})\omega_z^* + g_{y\to\omega}v_y^*, \quad \tilde{e}_{a} = (1 + g_{e_a})e_{a}, \\[-2pt]
\tilde{\psi}^{\text{rem}} &= \psi^{\text{rem}} + g_\psi \sin(\psi^{\text{rem}} / 2),
\end{aligned}
\label{eq:gains}
\end{equation}
for $a \in \{x, y\}$, with the cycle index omitted, where $\tilde{\psi}^{\text{rem}}$ updates the remaining-heading entries of $\tilde{\mathbf{c}}_t$. The heading correction is odd in $\psi^{\text{rem}}$ and vanishes once the target heading is reached. The coupling terms $g_{\text{arc}}\omega_z^*$ and $g_{y\to\omega}v_y^*$ compensate sideslip on arcs and lateral-yaw coupling. Omitting forward-to-yaw coupling ensures that straight walking with $v_y^* = \omega_z^* = 0$ receives no yaw correction and that a zero command remains zero.

\textit{Training.} $\mathcal{G}_\theta$ is trained on sampled planning contexts $(\mathbf{H}, \mathbf{P}, \mathbf{c})$ without new simulation rollouts, such that the predicted displacement of the corrected reference matches the planned displacement of the uncorrected one. With a shared noise sample $\boldsymbol{\xi}$, differentiable Euler integration through $\pi_\phi$ gives the uncorrected reference $\mathbf{R}^* = \pi_\phi(\mathbf{H}, \mathbf{P}, \mathbf{c}; \boldsymbol{\xi})$ and the corrected reference $\tilde{\mathbf{R}} = \pi_\phi(\mathbf{H}, \mathbf{P}, \tilde{\mathbf{c}}; \boldsymbol{\xi})$. Evaluating $\mathbf{f}_{\text{ref}}$ on the frames generated after the committed prefix and backpropagating through $\mathcal{F}_\eta$ and $\pi_\phi$, we minimize
\begin{equation}
\begin{aligned}[b]
\mathcal{L}(\theta) = {} & \sum_{a} w_a \big(\mu_a + \kappa \sigma_a\big) \\
& + \lambda_{\text{unc}} \sum_{a} \operatorname{Var}_{m}\big(\Delta\hat{p}_{a}^{(m)}\big) + \lambda_{\text{reg}}\|\mathbf{g}\|_{\mathbf{W}}^2,
\end{aligned}
\label{eq:correction_loss}
\end{equation}
averaged over sampled contexts, where $\Delta\hat{p}^{(m)}_a$ is the reference-branch prediction of member $m$ for $(\mathbf{H}, \tilde{\mathbf{R}})$ along axis $a \in \{x, y, \psi\}$, $\mu_a$ and $\sigma_a$ are the ensemble mean and standard deviation of its normalized Huber error with respect to $\Delta\mathbf{p}_{\text{ref}}(\mathbf{R}^*)$, and $w_a$, $\kappa$, $\lambda_{\text{unc}}$, $\lambda_{\text{reg}}$, and the diagonal $\mathbf{W}$ are weights. Differentiating through the execution model avoids the range limits of supervised inverse models on trackers with strong under-tracking, and the ensemble-variance term~\cite{yu2020mopo,li2025rwmu} keeps the gains within the range covered by the training data. Because the local target in Section~\ref{subsec:planner} integrates the uncorrected $\mathbf{v}^*$, the three modules divide the tracking problem as follows: $\mathcal{G}_\theta$ cancels the tracker's systematic execution bias in feedforward, $\mathcal{F}_\eta$ senses the remaining displacement residual, and $\pi_\phi$ absorbs zero-mean kinematic and transient errors through $\mathbf{e}_t$, yielding unbiased steady-state velocity tracking in expectation, to the extent that $\mathcal{F}_\eta$ captures the tracker's execution error.

\section{Experiments}
\label{sec:experiments}

We evaluate \textsc{EchoLoco} with three trackers in simulation and onboard a Unitree G1. Sections~\ref{subsec:rq1} to~\ref{subsec:rq3} examine the planner inputs, compare against odometry and RL fine-tuning baselines, and analyze the components. Sections~\ref{subsec:rq4} and~\ref{subsec:hardware} evaluate real-time behavior, robustness to dynamics changes, and real-robot deployment.

\subsection{Experimental Setup}
\label{subsec:setup}
Simulation experiments use a $29$-DoF Unitree G1 in MuJoCo~\cite{todorov2012mujoco} with $50\,\text{Hz}$ control and three trackers of different architecture. ScaleBFM~\cite{zeng2026scalebfm} runs a causal Transformer on short windows of local rigid-body targets and shows phase-dependent velocity tracking lag. SONIC~\cite{luo2025sonic} tracks a $16$-frame quantized lookahead window spanning $0.5\,\text{s}$; a $0.2\,\text{s}$ cross-fade at command switches reduces its peak joint-velocity jumps by $85.8\%$. BFM-Zero~\cite{li2026bfmzero} projects future references onto a $256$-D forward-backward latent space~\cite{pirotta2024fast} and shows the largest deviations: a low-speed dead zone in backward walking, lateral-yaw coupling, an $83\,\text{mm}$ keypoint offset dominated by crouching, and a ratio of realized to commanded yaw of about $0.56$.

The planner has $9.11$M parameters, is trained once for $40{,}000$ steps, and is shared by all trackers, with $B_{xy} = 0.40\,\text{m}$, $B_\psi = 20^\circ$, relabeling probability $0.5$, and $16$ Euler steps at deployment. Each tracker receives the same adaptation budget. The execution model has three members with $7.71$M parameters at deployment and is trained for $5{,}500$ steps on $760$ short rollouts, about $25{,}700$ windows disjoint from evaluation, with a pose composition loss over $10$ cycles or $2.0\,\text{s}$. The correction policy has $0.46$M parameters and is trained on $600$ sampled planning episodes, differentiating through $8$ Euler steps of the planner. As state-estimation baselines, contact-aided InEKF~\cite{hartley2020contact} fuses the pelvis IMU, leg kinematics, and torque-based contact weights at $50\,\text{Hz}$, as available on the stock G1 without foot force sensors, and TLIO~\cite{liu2020tlio} is trained on the same $760$ rollouts. Open loop takes its odometry from the planned kinematic reference, which assumes perfect tracking.

The main benchmark averages three training and evaluation seeds with $240$ held-out episodes each, covering in-place turns from $1^\circ$ to $180^\circ$ with $5\,\text{s}$ holds, omnidirectional and circular-arc walking at $0.25$ to $0.75\,\text{m/s}$, emergency stops, and walk-turn-walk sequences. Ablations use one held-out split. We report the path-normalized translational drift $\delta_{xy}$, the arc cross-track RMSE $E_{\text{cte}}$, the turn heading error $E_{\text{turn}}$ over pivots and walk-turn-walk trials, and the arc heading error $E_{\text{arc}}$. All methods that act only on the planner command keep $100\%$ survival without degrading keypoint tracking, foot slip, or post-stop settling.

\begin{table}[t]
\caption{Planner Input Ablation on ScaleBFM. The First Four Rows Run Open Loop.}
\label{tab:planner_cond}
\centering
\renewcommand{\arraystretch}{0.92}
\footnotesize
\setlength{\tabcolsep}{3.2pt}
\resizebox{\columnwidth}{!}{%
\begin{tabular}{lcccc}
\toprule
Planner Inputs & $\delta_{xy}$ (\%)$\downarrow$ & $E_{\text{cte}}$ (cm)$\downarrow$ & $E_{\text{turn}}$ ($^\circ$)$\downarrow$ & $E_{\text{arc}}$ ($^\circ$)$\downarrow$ \\
\midrule
Velocity only & 43.79 & 17.65 & 22.17 & 19.50 \\
+ Initial heading ($2.0\,\text{s}$ history) & 45.98 & 12.65 & 37.26 & 25.56 \\
+ Remaining heading & 46.97 & 14.30 & \textbf{1.68} & 29.75 \\
+ Remaining heading + pose error & 21.85 & 15.59 & 1.71 & 5.33 \\
\midrule
\rowcolor{oursbg}\textbf{+ Odometry + correction (\textsc{EchoLoco})} & \textbf{5.55} & \textbf{9.91} & \textbf{1.68} & \textbf{4.43} \\
\bottomrule
\end{tabular}%
}
\end{table}

\begin{table*}[t]
\caption{Main Benchmark Across Three Trackers (Mean$\pm$Std over Three Seeds; Lower Is Better). Both RL Baselines Use Execution-Model Odometry; for ASAP, the Model Is Refitted on 760 New Rollouts of the Adapted Tracker. Bold Marks the Best Non-Privileged Mean.}
\label{tab:main_benchmark}
\centering
\renewcommand{\arraystretch}{1.04}
\footnotesize
\setlength{\tabcolsep}{2.4pt}
\resizebox{\textwidth}{!}{%
\begin{tabular}{lllcccccccccccc}
\toprule
 & & & \multicolumn{4}{c}{\textbf{ScaleBFM}~\cite{zeng2026scalebfm}} & \multicolumn{4}{c}{\textbf{SONIC}~\cite{luo2025sonic}} & \multicolumn{4}{c}{\textbf{BFM-Zero}~\cite{li2026bfmzero}} \\
\cmidrule(lr){4-7} \cmidrule(lr){8-11} \cmidrule(lr){12-15}
Method & Odometry & Adaptation & $\delta_{xy}$\,(\%) & $E_{\text{cte}}$\,(cm) & $E_{\text{turn}}$\,($^\circ$) & $E_{\text{arc}}$\,($^\circ$) & $\delta_{xy}$\,(\%) & $E_{\text{cte}}$\,(cm) & $E_{\text{turn}}$\,($^\circ$) & $E_{\text{arc}}$\,($^\circ$) & $\delta_{xy}$\,(\%) & $E_{\text{cte}}$\,(cm) & $E_{\text{turn}}$\,($^\circ$) & $E_{\text{arc}}$\,($^\circ$) \\
\midrule
Open loop & Kinematic reference & -- & $21.66{\scriptscriptstyle\pm 0.14}$ & $15.75{\scriptscriptstyle\pm 0.12}$ & $1.79{\scriptscriptstyle\pm 0.06}$ & $4.93{\scriptscriptstyle\pm 0.43}$ & $15.94{\scriptscriptstyle\pm 0.10}$ & $17.06{\scriptscriptstyle\pm 0.69}$ & $2.84{\scriptscriptstyle\pm 0.08}$ & $5.18{\scriptscriptstyle\pm 0.52}$ & $34.94{\scriptscriptstyle\pm 0.35}$ & $77.67{\scriptscriptstyle\pm 0.86}$ & $35.75{\scriptscriptstyle\pm 0.19}$ & $90.00{\scriptscriptstyle\pm 0.77}$ \\
\cmidrule{1-15}
InEKF~\cite{hartley2020contact} & IMU + leg kin. & -- & $7.69{\scriptscriptstyle\pm 0.07}$ & $10.33{\scriptscriptstyle\pm 0.29}$ & $3.62{\scriptscriptstyle\pm 0.19}$ & $5.38{\scriptscriptstyle\pm 0.51}$ & $8.64{\scriptscriptstyle\pm 0.16}$ & $12.37{\scriptscriptstyle\pm 0.17}$ & $3.60{\scriptscriptstyle\pm 0.23}$ & $5.09{\scriptscriptstyle\pm 0.85}$ & $14.18{\scriptscriptstyle\pm 0.43}$ & $41.94{\scriptscriptstyle\pm 0.43}$ & $15.15{\scriptscriptstyle\pm 0.12}$ & $31.64{\scriptscriptstyle\pm 1.21}$ \\
TLIO~\cite{liu2020tlio} & Learned inertial & -- & $7.98{\scriptscriptstyle\pm 0.21}$ & $11.25{\scriptscriptstyle\pm 0.22}$ & $2.70{\scriptscriptstyle\pm 0.06}$ & $5.40{\scriptscriptstyle\pm 0.18}$ & $8.75{\scriptscriptstyle\pm 0.19}$ & $12.30{\scriptscriptstyle\pm 0.54}$ & $2.66{\scriptscriptstyle\pm 0.11}$ & $4.82{\scriptscriptstyle\pm 0.49}$ & $14.36{\scriptscriptstyle\pm 0.07}$ & $40.31{\scriptscriptstyle\pm 0.64}$ & $15.38{\scriptscriptstyle\pm 0.21}$ & $31.73{\scriptscriptstyle\pm 0.29}$ \\
\cmidrule{1-15}
ASAP~\cite{he2025asap} & Refitted exec.\ model & RL (tracker residual) & $7.49{\scriptscriptstyle\pm 0.44}$ & $10.75{\scriptscriptstyle\pm 0.59}$ & $1.91{\scriptscriptstyle\pm 0.08}$ & $\mathbf{4.10}{\scriptscriptstyle\pm 0.26}$ & $9.34{\scriptscriptstyle\pm 0.25}$ & $11.80{\scriptscriptstyle\pm 1.10}$ & $\mathbf{2.19}{\scriptscriptstyle\pm 0.20}$ & $4.33{\scriptscriptstyle\pm 0.54}$ & $17.72{\scriptscriptstyle\pm 1.08}$ & $37.36{\scriptscriptstyle\pm 4.21}$ & $14.67{\scriptscriptstyle\pm 0.66}$ & $24.25{\scriptscriptstyle\pm 0.77}$ \\
DPPO~\cite{ren2025dppo} & Execution model & RL (planner) & $7.42{\scriptscriptstyle\pm 0.34}$ & $9.98{\scriptscriptstyle\pm 0.23}$ & $1.95{\scriptscriptstyle\pm 0.23}$ & $4.60{\scriptscriptstyle\pm 0.77}$ & $9.24{\scriptscriptstyle\pm 0.38}$ & $11.40{\scriptscriptstyle\pm 0.34}$ & $2.42{\scriptscriptstyle\pm 0.22}$ & $\mathbf{4.07}{\scriptscriptstyle\pm 0.19}$ & $16.05{\scriptscriptstyle\pm 0.55}$ & $41.37{\scriptscriptstyle\pm 1.53}$ & $18.23{\scriptscriptstyle\pm 0.21}$ & $29.04{\scriptscriptstyle\pm 3.19}$ \\
\cmidrule{1-15}
\rowcolor{oursbg}\textbf{\textsc{EchoLoco} (ours)} & Execution model & Grad.\ (command) & $\mathbf{5.21}{\scriptscriptstyle\pm 0.24}$ & $\mathbf{9.63}{\scriptscriptstyle\pm 0.23}$ & $\mathbf{1.77}{\scriptscriptstyle\pm 0.10}$ & $4.15{\scriptscriptstyle\pm 0.51}$ & $\mathbf{7.35}{\scriptscriptstyle\pm 0.12}$ & $\mathbf{11.27}{\scriptscriptstyle\pm 0.44}$ & $2.27{\scriptscriptstyle\pm 0.08}$ & $4.14{\scriptscriptstyle\pm 0.13}$ & $\mathbf{13.58}{\scriptscriptstyle\pm 0.33}$ & $\mathbf{27.25}{\scriptscriptstyle\pm 2.28}$ & $\mathbf{9.11}{\scriptscriptstyle\pm 0.11}$ & $\mathbf{18.97}{\scriptscriptstyle\pm 3.09}$ \\
\midrule
\textit{Privileged pose (w/o corr.)} & \textit{Ground truth} & -- & \textit{$7.19{\scriptscriptstyle\pm 0.05}$} & \textit{$9.41{\scriptscriptstyle\pm 0.20}$} & \textit{$1.39{\scriptscriptstyle\pm 0.07}$} & \textit{$4.16{\scriptscriptstyle\pm 0.19}$} & \textit{$7.93{\scriptscriptstyle\pm 0.04}$} & \textit{$11.16{\scriptscriptstyle\pm 0.05}$} & \textit{$1.53{\scriptscriptstyle\pm 0.04}$} & \textit{$3.73{\scriptscriptstyle\pm 0.12}$} & \textit{$13.53{\scriptscriptstyle\pm 0.07}$} & \textit{$40.99{\scriptscriptstyle\pm 0.30}$} & \textit{$15.76{\scriptscriptstyle\pm 0.05}$} & \textit{$32.48{\scriptscriptstyle\pm 0.79}$} \\
\bottomrule
\end{tabular}%
}
\end{table*}

\subsection{Planner Inputs}
\label{subsec:rq1}
Table~\ref{tab:planner_cond} shows that turning and drift recovery require different inputs. With velocity commands only, the planner cannot infer the angular extent of a pivot, which leads to large heading errors, especially in walk-turn-walk sequences. Adding only the initial heading with a $2.0\,\text{s}$ history performs worse: once the start of the turn leaves the context window, the planner no longer knows how much rotation has been completed and stalls mid-turn. Conditioning on the remaining heading enables natural target-angle pivots with $E_{\text{turn}} = 1.68^\circ$, yet leaves translational drift and arc heading error unchanged; even with ground-truth pose, $\delta_{xy}$ remains at $46.96\%$, because walking and arcs are driven by $\mathbf{v}^*$, not by the turn entries. Adding the pose error halves the open-loop drift to $21.85\%$ and restores arc heading alignment: even without tracker feedback, $\mathbf{e}_t$ measures the discrepancy between the integrated command $\mathbf{v}^*$ and the planner's generated reference, which is the planner's kinematic velocity compensation. Adding $\mathcal{F}_\eta$ and $\mathcal{G}_\theta$ then compensates the tracker's physical execution error, reaching the lowest error on all metrics without hand-tuned feedback gains.

\subsection{Comparison with Odometry and RL Fine-Tuning}
\label{subsec:rq2}
Table~\ref{tab:main_benchmark} compares \textsc{EchoLoco} with state-estimation and RL fine-tuning baselines, and Fig.~\ref{fig:teaser} shows a representative rollout. A static three-parameter affine velocity calibration still leaves $\delta_{xy}$ at $12.03\%$, $15.69\%$, and $33.64\%$, showing that the deviations depend on gait phase and walking direction rather than on a constant gain. Compared with contact-aided InEKF and with TLIO trained on the same data, \textsc{EchoLoco} lowers all four metrics on every tracker using measured joint states only. In a sensor-noise sweep on the held-out split, noise-free InEKF still drifts by $6.74\%$, $7.88\%$, and $13.73\%$ on the three trackers, compared with $5.55\%$, $7.43\%$, and $13.45\%$ for \textsc{EchoLoco}. The main limitation of state estimation is causality rather than noise: slip and yaw under-tracking are detected only after touchdown. On BFM-Zero, InEKF, TLIO, and ground-truth pose feedback reach similar arc and heading errors, since pose feedback cannot recover rotation lost within a stride. Because $\mathcal{G}_\theta$ removes systematic execution bias ahead of the $0.4\,\text{s}$ committed prefix rather than relying on steady-state feedback lag, \textsc{EchoLoco} attains lower $\delta_{xy}$ than uncorrected ground-truth pose feedback on ScaleBFM and SONIC, and on BFM-Zero reduces $E_{\text{turn}}$ by $42\%$ relative to it.

Both RL baselines use the same execution-model odometry as \textsc{EchoLoco}; without it, ASAP drifts by $15\%$ to $32\%$. Since the $50\,\text{Hz}$ residuals that ASAP~\cite{he2025asap} adds to the tracker's actions change the tracker dynamics, we refit its execution model on $760$ new rollouts of the adapted tracker. \textsc{EchoLoco} still attains the lowest $\delta_{xy}$ and $E_{\text{cte}}$ on all three trackers without new simulation rollouts, while ASAP and DPPO remain competitive in turn and arc heading on ScaleBFM and SONIC. ASAP also increases foot slip on BFM-Zero by $50\%$ and impairs post-stop settling, indicating that joint-level residual rewards trade gait quality for short-horizon velocity gains. DPPO~\cite{ren2025dppo} preserves gait quality through KL regularization with $\beta_{\text{KL}} = 0.15$, but the same regularization limits compensation on BFM-Zero, and it requires a separate $9.11$M-parameter planner per tracker. Without KL regularization, the ScaleBFM drift $\delta_{xy}$ rises to $20.30\%$ and post-stop settling degrades.

\begin{table}[t]
\caption{Component Ablation Across Three Trackers.}
\label{tab:ablations}
\centering
\renewcommand{\arraystretch}{0.92}
\footnotesize
\setlength{\tabcolsep}{2.2pt}
\resizebox{\columnwidth}{!}{%
\begin{tabular}{llcccccc}
\toprule
Tracker & Variant & Odom. & Corr. & $\delta_{xy}$ (\%)$\downarrow$ & $E_{\text{cte}}$ (cm)$\downarrow$ & $E_{\text{turn}}$ ($^\circ$)$\downarrow$ & $E_{\text{arc}}$ ($^\circ$)$\downarrow$ \\
\midrule
\multirow{3}{*}{ScaleBFM} & Open loop & -- & -- & 21.85 & 15.59 & 1.71 & 5.33 \\
 & \textsc{EchoLoco} w/o correction & \checkmark & -- & 7.47 & 10.34 & \textbf{1.60} & \textbf{4.42} \\
 & \cellcolor{oursbg}\textbf{\textsc{EchoLoco}} & \cellcolor{oursbg}\checkmark & \cellcolor{oursbg}\checkmark & \cellcolor{oursbg}\textbf{5.55} & \cellcolor{oursbg}\textbf{9.91} & \cellcolor{oursbg}1.68 & \cellcolor{oursbg}4.43 \\
\midrule
\multirow{3}{*}{SONIC} & Open loop & -- & -- & 15.91 & 17.91 & 2.81 & 5.71 \\
 & \textsc{EchoLoco} w/o correction & \checkmark & -- & 8.92 & 12.40 & 2.43 & 5.04 \\
 & \cellcolor{oursbg}\textbf{\textsc{EchoLoco}} & \cellcolor{oursbg}\checkmark & \cellcolor{oursbg}\checkmark & \cellcolor{oursbg}\textbf{7.43} & \cellcolor{oursbg}\textbf{11.34} & \cellcolor{oursbg}\textbf{2.37} & \cellcolor{oursbg}\textbf{4.03} \\
\midrule
\multirow{3}{*}{BFM-Zero} & Open loop & -- & -- & 35.18 & 78.14 & 35.54 & 89.72 \\
 & \textsc{EchoLoco} w/o correction & \checkmark & -- & 16.12 & 43.22 & 18.83 & 28.89 \\
 & \cellcolor{oursbg}\textbf{\textsc{EchoLoco}} & \cellcolor{oursbg}\checkmark & \cellcolor{oursbg}\checkmark & \cellcolor{oursbg}\textbf{13.45} & \cellcolor{oursbg}\textbf{24.05} & \cellcolor{oursbg}\textbf{9.03} & \cellcolor{oursbg}\textbf{14.72} \\
\bottomrule
\end{tabular}%
}
\end{table}

\subsection{Ablations}
\label{subsec:rq3}
Table~\ref{tab:ablations} verifies the division of labor among the planner, the execution model, and the correction policy. Starting from the open-loop row, where only the planner's kinematic self-correction acts, odometry from $\mathcal{F}_\eta$ senses the realized physical residual and removes most of the drift through $\mathbf{e}_t$, while $\mathcal{G}_\theta$ cancels the remaining steady-state tracker bias. Command correction addresses two tracker-specific deficits. On ScaleBFM and SONIC, it compensates steady-state velocity lag before the committed prefix locks in, which improves translational and arc tracking while turns remain accurate. On BFM-Zero, odometry alone cannot overcome yaw under-tracking, and command correction roughly halves the turn and arc heading errors. Within $\mathcal{F}_\eta$, conditioning on the queued reference rather than on past joint states alone reduces the ScaleBFM turn error from $5.98^\circ$ to $1.60^\circ$. Mirror symmetry~\eqref{eq:mirror}, the multi-step composition loss, and the joint-feedback branch together reduce the $2\,\text{s}$ yaw drift of model rollouts by $29\%$. Within $\mathcal{G}_\theta$, multiplicative gains~\eqref{eq:gains} remove the $3.48^\circ/\text{s}$ straight-walking yaw leakage of additive corrections, and gradient-based training with the ensemble-variance term~\eqref{eq:correction_loss} avoids both the large-turn range limits of supervised inverse models and the high variance of zero-order optimization.

\begin{table}[t]
\caption{Planning Overruns and Unseen Dynamics on ScaleBFM ($\delta_{xy}$ in \%).}
\label{tab:robustness}
\centering
\renewcommand{\arraystretch}{0.92}
\footnotesize
\setlength{\tabcolsep}{3.2pt}
\resizebox{\columnwidth}{!}{%
\begin{tabular}{lccc}
\toprule
\multicolumn{4}{l}{\textit{(a) Planning overruns}} \\
Variant & $0\%$ overrun & $15\%$ overrun & $30\%$ overrun \\
\midrule
w/o correction, planned-reference fallback & 7.43 & 9.50 & 10.74 \\
w/o correction, buffered-prefix odometry & 7.73 & 7.91 & 8.08 \\
\rowcolor{oursbg}\textbf{\textsc{EchoLoco}}, buffered-prefix odometry & \textbf{5.60} & \textbf{5.80} & \textbf{5.97} \\
\midrule
\multicolumn{4}{l}{\textit{(b) Unseen dynamics}} \\
Method & $+2.5\,\text{kg}$ payload & $0.85\times$ stiffness & $20\,\text{ms}$ delay \\
\midrule
Open loop & 21.92 & 21.92 & 15.76 \\
InEKF~\cite{hartley2020contact} & 7.17 & 7.26 & 7.13 \\
\cmidrule{1-4}
\rowcolor{oursbg}\textsc{EchoLoco} (zero-shot) & 6.47 & \textbf{5.79} & 8.95 \\
\rowcolor{oursbg}\textsc{EchoLoco} (+160 sim rollouts) & \textbf{5.82} & 5.96 & \textbf{6.39} \\
\bottomrule
\end{tabular}%
}
\end{table}

\subsection{Real-Time Performance and Robustness}
\label{subsec:rq4}
On the Jetson Orin NX of the G1, ScaleBFM runs in $2.42\,\text{ms}$ per control step. A $16$-step planner rollout takes $50.2\,\text{ms}$ on average in TensorRT FP32, and the correction policy takes $7.56\,\text{ms}$ on the CPU in ONNX Runtime. Since the correction is a single forward pass, it avoids the latency of test-time guidance with multiple rollouts~\cite{karunratanakul2023gmd} or multi-sample command search, both of which exceed the $200\,\text{ms}$ planning cycle in our implementation. With the $50\,\text{Hz}$ and $5\,\text{Hz}$ loops running concurrently, stage~1 of the execution model runs in $39.6\,\text{ms}$ on a background thread and stage~2 takes $7.19\,\text{ms}$. For ScaleBFM, its $0.1\,\text{s}$ future-frame requirement and a margin of one $20\,\text{ms}$ control period leave an installation budget of $246.7\,\text{ms}$ within the committed prefix. Planning finishes in $56.8\,\text{ms}$ median and $130.8\,\text{ms}$ maximum, leaving at least $240.8\,\text{ms}$ and a median of $1.28\,\text{s}$ of buffered reference. Table~\ref{tab:robustness}a shows the effect of planning overruns: falling back to the planned reference adds drift whenever a cycle is late, whereas evaluating the remaining $33$ queued frames keeps $\delta_{xy}$ nearly constant up to a $30\%$ overrun rate.

Table~\ref{tab:robustness}b evaluates unseen dynamics without modifying either policy. A $+2.5\,\text{kg}$ eccentric torso payload or a $0.85\times$ motor stiffness changes the leg compliance, which appears directly in the joint tracking errors. Zero-shot \textsc{EchoLoco} compensates both and outperforms InEKF, whose inertial estimates degrade under foot-impact transients. A $20\,\text{ms}$ actuation delay instead shifts the contact phase relative to the reference, which the zero-shot execution model does not capture. Refitting $\mathcal{F}_\eta$ and $\mathcal{G}_\theta$ with $160$ additional simulation rollouts restores accuracy and outperforms InEKF, without RL fine-tuning of the tracker or the planner.

\begin{figure}[t]
\centering
\includegraphics[width=\columnwidth]{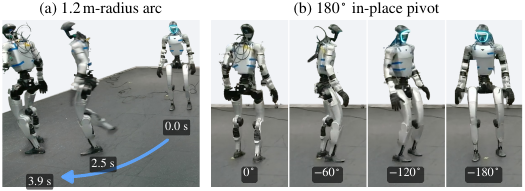}
\caption{Real-robot experiments on the Unitree G1 with calibrated \textsc{EchoLoco} and ScaleBFM. (a) Time-lapse composite of a $1.2\,\text{m}$-radius curved walk and (b) horizontally centered keyframe sequence of a $180^\circ$ in-place pivot.}
\label{fig:hardware_g1}
\end{figure}

\subsection{Real-Robot Experiments}
\label{subsec:hardware}
We deploy the full stack with ScaleBFM as the tracker onboard a stock $29$-DoF Unitree G1 with rubber feet and no foot contact sensors in a $5.5\,\text{m} \times 2.5\,\text{m}$ arena, with results in Fig.~\ref{fig:hardware_g1} and Table~\ref{tab:hardware_g1}. Five retroreflective markers affixed to the pelvis link define the root rigid body tracked by a $120\,\text{Hz}$ optical motion-capture system for ground-truth evaluation and calibration. Over $3{,}253$ onboard planning cycles, no deadline is missed, and at deployment \textsc{EchoLoco} uses only the queued reference and measured joint states. Each method is evaluated on the same $21$ trials, spanning $3.0\,\text{m}$ walks, $1.2\,\text{m}$-radius arcs, turns up to $\pm 180^\circ$, $2.0\,\text{m}$ shuttles, and $8.31\,\text{m}$ closed loops lasting $28.6\,\text{s}$; all methods achieve $100\%$ survival. Rubber-foot compliance and floor friction cause large open-loop tracking errors of $\delta_{xy} = 12.21\%$ and $E_{\text{turn}} = 7.79^\circ$, especially in lateral and backward walking. Contact-aided InEKF lowers translational and turn drift relative to open loop, but foot-impact transients degrade its heading estimate on curved walks, raising $E_{\text{arc}}$ to $14.98^\circ$ and $E_{\text{cte}}$ to $8.92\,\text{cm}$. Without any real-robot data, zero-shot \textsc{EchoLoco} outperforms both open loop and InEKF on all four metrics in Table~\ref{tab:hardware_g1}.

\begin{table}[t]
\caption{Real-Robot Results with ScaleBFM on the 29-DoF Unitree G1 ($21$ Trials per Method).}
\label{tab:hardware_g1}
\centering
\renewcommand{\arraystretch}{0.92}
\footnotesize
\setlength{\tabcolsep}{3.0pt}
\resizebox{\columnwidth}{!}{%
\begin{tabular}{lccccc}
\toprule
Method & Odometry & $\delta_{xy}$ (\%)$\downarrow$ & $E_{\text{cte}}$ (cm)$\downarrow$ & $E_{\text{turn}}$ ($^\circ$)$\downarrow$ & $E_{\text{arc}}$ ($^\circ$)$\downarrow$ \\
\midrule
Open loop & Kinematic reference & 12.21 & 8.48 & 7.79 & 9.93 \\
InEKF~\cite{hartley2020contact} & IMU + leg kin. & 7.96 & 8.92 & 3.58 & 14.98 \\
\cmidrule{1-6}
\textsc{EchoLoco} (zero-shot) & Execution model & 7.47 & 7.47 & 3.42 & \textbf{8.51} \\
\textsc{EchoLoco} w/o correction (+100 real clips) & Execution model & 6.85 & 6.00 & \textbf{3.29} & 9.85 \\
\rowcolor{oursbg}\textbf{\textsc{EchoLoco} (+100 real clips)} & Execution model & \textbf{6.50} & \textbf{5.39} & 3.32 & 10.01 \\
\midrule
\textit{Motion capture (w/o corr.)} & \textit{Motion capture} & \textit{7.14} & \textit{6.11} & \textit{3.32} & \textit{9.73} \\
\bottomrule
\end{tabular}%
}
\end{table}

For calibration, we collect $100$ short clips totaling $10.6\,\text{min}$, disjoint from the evaluation trials; $92$ clean clips yield $2{,}235$ windows. We refit the execution model on a balanced mix of simulation and real data and retrain the correction policy without new rollouts. Calibration reduces the odometry error over one $0.2\,\text{s}$ cycle to $1.09\,\text{cm}$ and $0.72^\circ$, lowering $\delta_{xy}$ from $7.47\%$ to $6.85\%$ and $E_{\text{cte}}$ from $7.47\,\text{cm}$ to $6.00\,\text{cm}$ before command correction. Adding the retrained correction policy further reduces $\delta_{xy}$ to $6.50\%$ and $E_{\text{cte}}$ to $5.39\,\text{cm}$. As in simulation, feedforward correction gives calibrated \textsc{EchoLoco} lower $\delta_{xy}$ and $E_{\text{cte}}$ than uncorrected motion-capture feedback, which reaches $7.14\%$ and $6.11\,\text{cm}$, while matching its turn error of $3.32^\circ$. Uncorrected motion capture attains a slightly lower $E_{\text{arc}}$ of $9.73^\circ$ versus $10.01^\circ$ because external pose measurements do not accumulate heading drift over extended curves, indicating that proprioceptive correction and intermittent global pose updates are complementary over long horizons.

\section{Conclusion}
\label{sec:conclusion}

We presented \textsc{EchoLoco}, which adapts a kinematic motion planner to pre-trained humanoid whole-body trackers while keeping both networks fixed. Goal conditioning on the remaining heading and a bounded pose error enables natural pivot turns to a target angle and drift recovery at the commanded speed. A tracker-specific execution model learned from short simulation rollouts provides proprioceptive odometry at deployment and gradients for a command correction policy during training. With three trackers in simulation and onboard a Unitree G1, \textsc{EchoLoco} outperforms inertial odometry baselines, and on the tracker with the strongest yaw under-tracking it reduces turn heading error by $42\%$ relative to ground-truth pose feedback. Because \textsc{EchoLoco} relies on joint-level signals, motion without a joint-level signature, such as walking on ice, remains unobservable, and drift still accumulates over long horizons; intermittent global pose updates can reset the pose error without changing the rest of the method.

{\emergencystretch=1em
\bibliographystyle{IEEEtran}
\bibliography{references}
}

\end{document}